\documentclass[journal]{IEEEtran}

\usepackage{cite}

\usepackage{xcolor}
\usepackage{graphicx}
\usepackage{cuted}
\usepackage{array}
\usepackage{makecell}
\usepackage[normalem]{ulem}

\ifCLASSINFOpdf
\else
\fi

\begin{document}
\title{Conditional Benefits of Pretraining for Seismic Monitoring: A Systematic Evaluation}

\author{Wang~Xinghao
        and~Mostafa~Mousavi
\thanks{W. Xinghao and M. Mousavi are with the Department of Earth and Planetary Sciences, Harvard University, Cambridge,
MA, 02138 USA e-mail: xinghao\_wang@fas.harvard.edu and smousavi@fas.harvard.edu.}%
}

\maketitle

\begin{abstract}
Pretrained foundation models (PFMs) have outperformed conventional deep learning methods in many scientific fields owing to their generality across tasks and data, and the seismology community has begun to apply them to seismic monitoring. However, the contribution of pretraining itself has not yet been evaluated systematically and rigorously. Here we compare each pretrained model with its randomly initialized counterpart of the same architecture and with a no-backbone baseline, on the single-station tasks of phase picking, origin time estimation and epicentral distance estimation. The evaluation covers five adaptation methods, four data levels, and models pretrained on text, speech, time series and seismic waveforms. We find that the value of pretraining is conditional: it helps when downstream labels are scarce, the backbone is frozen, or the test data are out of distribution. With abundant in-distribution labels and a trainable backbone, a randomly initialized model can reach the same performance after adequate training. The same pattern holds across these pretraining modalities, and neither a larger model nor more pretraining leads to better downstream performance. Moreover, an unsuitable macro-architecture affects downstream performance far more than pretraining does, as in origin time estimation, which depends on bidirectional attention. We also find that the common practice of using one learning rate for all models and training them for a fixed step budget distorts the measured pretraining gain. For instance, in more than one third of the settings, the conclusion drawn at an early fixed step differs from the one at convergence. Our results indicate that future seismic foundation models should target low-label transfer and out-of-distribution generalization, adopt an architecture suited to the monitoring tasks, and be validated through strictly controlled comparisons.
\end{abstract}

\IEEEpeerreviewmaketitle

\section{Introduction}
\IEEEPARstart{S}{eismic} waveforms are time series of ground motion recorded at seismic stations. They provide key information about the origin time, location, size and source properties of earthquake events. Seismic monitoring, which identifies earthquakes in large volumes of recorded waveforms and determines their attributes, is a fundamental task in seismology. The earthquake catalogs it produces are an indispensable input to downstream research, such as delineating fault structure and seismicity, studying the physics of the earthquake source, and assessing seismic hazard \cite{ross2019,kato2012,gerstenberger2020}.
As observational technology has advanced, the volume of waveform data has grown rapidly, and monitoring methods have evolved toward greater accuracy and efficiency. Phase picking is a representative case. It first relied on manual picks by analysts. Then automatic algorithms, such as the energy-ratio STA/LTA trigger~\cite{allen1978} and methods based on the Akaike information criterion~\cite{sleeman1999}, significantly improved its efficiency. And template matching based on waveform similarity~\cite{gibbons2006,shelly2007} later raised its accuracy to a new level. Earthquake location followed a similar path, from linearized iterative inversion~\cite{geiger1912} to nonlinear probabilistic location~\cite{lomax2000} and double-difference relative location~\cite{waldhauser2000}, with precision improving from kilometers to hundreds of meters. These methods have steadily reduced human involvement and lowered the magnitude of the smallest detectable events, but they still depend on hand-designed features or known template events.

The recent adoption of deep learning (DL) marks a leap in this direction. Existing DL methods train a neural network on a labeled dataset, the resulting model then can perform end-to-end inference for a specific task on similar data, which has transformed both the accuracy and the efficiency of monitoring workflows. For example, EQTransformer~\cite{mousavi2020} trains a hybrid network of convolutional, recurrent and attention layers on the STEAD dataset \cite{stead} to detect events and pick phases. Applied to five weeks of continuous records from the 2000 Tottori earthquake sequence in Japan, it detected and located about twice as many earthquakes while using less than one third of the stations. For source parameter estimation, TEAM-LM~\cite{munchmeyer2021} uses a transformer to combine waveforms from multiple stations and directly estimate earthquake location and magnitude. With such models chained into a complete workflow, Tan et al.~\cite{tan2021} built a catalog of the 2016--2017 Central Italy sequence that contains about an order of magnitude more events than the routine catalog.

However, this framework also has well-recognized inherent limitations: a model is confined to the task it was trained for, and its performance degrades on data outside its training distribution~\cite{munchmeyer2022}. Pretrained foundation models (PFMs) are a more advanced paradigm that has addressed similar problems in many fields. A large model is first pretrained on massive data with self-supervision, which requires essentially no labels. The model thereby learns general representations that are task-agnostic and easy to transfer, so that light fine-tuning is enough to achieve strong performance on downstream tasks with diverse objectives and data distributions. This generality across data and tasks greatly reduces the need to retrain a model for every task, which gives the paradigm an advantage in both performance and efficiency. In recent years, PFMs have also repeatedly shown advantages over conventional DL in the sciences. For example, Aurora~\cite{bodnar2025} is pretrained on over one million hours of Earth system data. And after fine-tuning, it can outperform the operational systems on various tasks at a significantly lower computational cost. This has led the seismology community to wonder whether PFMs can once again transform the accuracy and efficiency of seismic monitoring.

Despite these advantages, as the core step in developing foundation models, pretraining presents significant challenges in technique and cost. For seismic waveforms, it is not yet clear what constitutes an effective pretraining method. To date, only a few works~\cite{liu2024seislm,saad2026utrans} have involved pretraining on seismic waveforms at relatively large scale. The gains they report mainly occur when downstream labels are scarce, and the conditions under which pretraining is helpful and by how much remain unclear. A recent evaluation of frozen seismic encoders~\cite{laurenti2026glorified} similarly found no benefits when labeled data is abundant, casting further doubt on the effectiveness of seismic pretraining. However, it does not compare the pretrained encoders with randomly initialized ones of the same architecture, and it always keeps the pretrained models frozen without fine-tuning them. Consequently, the evaluation cannot determine how much the pretrained weights contribute, nor whether its conclusion would hold under other adaptation methods, label availability, and downstream data distributions. Meanwhile, developing a self-supervised pretraining algorithm requires extensive trial and error, and each experiment at large scale is computationally expensive~\cite{strubell2019,schwartz2020}. Together, these obstacles have blocked development of a seismic monitoring foundation model that could address aforementioned limitations and left pretraining effectiveness without systematic, rigorous evaluation. Against this background, before the community invests heavily in pretraining, we set out to assess its effectiveness for seismic monitoring and how its benefits vary with pretraining, fine-tuning, and downstream data. Our aim is to provide a basic understanding of pretraining in this field, as well as reasonable expectations for future research.

Conducting such a study is challenging given that seismic foundation models are still scarce and at an early stage of development. To establish the effect of pretraining empirically, models that are pretrained and then fine-tuned must be fairly compared with those trained from scratch~\cite{he2019,tan2024,zheng2025,qiu2026}. Fortunately, this comparison can extend beyond models that were pretrained on seismic waveforms. Some studies suggest that pretraining on a large scale yields general representations that transcend specific data modalities~\cite{lu2022,zhou2023,wang2026seismollm}. Although this remains a matter of debate, many studies have found that it is a promising alternative to pretraining within the same modality. SeisMoLLM~\cite{wang2026seismollm} is one such example, finding that a language PFM can benefit seismic monitoring tasks. But it also did not systematically explore this benefit across a broader range of settings. We therefore carry out the evaluation at two levels. First, we use an existing self-supervised seismic model \cite{liu2024seislm} as direct evidence of pretraining within the same modality. Second, we include foundation models pretrained on text, speech, and general time series to systematically test whether pretraining on general sequential data is effective for seismic monitoring. This model set can inform the debate over whether learned representations generalize across modalities, while also enabling controlled comparisons across pretraining modalities.

In this work, we present a systematic, large-scale empirical study of pretraining for seismic monitoring, which to our knowledge is the first comprehensive assessment of its benefits and limitations. We compare every pretrained model with a randomly initialized model of the same architecture and with an ablated model that has no PFM backbone. This allows us to separate the contribution of the pretrained weights from that of the architecture. All models are multi-task, using a single backbone to jointly learn single-station monitoring tasks including P- and S-phase picking, origin time estimation and epicentral distance estimation. The comparison also aligns with the promise of foundation models' task versatility, rather than specialised performance for a single task. It covers five adaptation methods, from using frozen PFM backbones to full fine-tuning, in two types of settings. One is in-distribution evaluation, where models are trained and tested using 5\%, 25\% or all downstream labels within one dataset. The other is out-of-distribution evaluation, where models are trained using a mixture of datasets and tested directly on other, previously unseen datasets. All models follow the same training protocol. Each model is trained to convergence at the better of two candidate learning rates. Our main contributions are as follows:
\begin{enumerate}
  \item \textbf{We identify where pretraining helps.} The value of pretraining is conditional: it compensates for insufficient downstream supervision, but does not raise the ceiling when supervision is sufficient. Compared to random initialization of the same architecture, pretrained weights only provide a measurable advantage when there are few downstream labels, when the target distribution is outside the training distribution or when the PFM backbone is frozen. If in-distribution labels are abundant and the PFM backbone is trainable, randomly initialized models can also reach the same performance.
  \item \textbf{The conclusions hold across pretrained models.} Although different pretrained models differ in absolute performance, the conclusion regarding pretraining versus training from scratch remains consistent across pretraining modalities. Differences between source modalities mainly appear when the PFM backbone is frozen.
  \item \textbf{Macro-architecture may matter more than pretraining scale.} Overall, encoder architectures clearly outperform decoder architectures. This is particularly evident in origin time estimation, which requires bidirectional modeling. In contrast, neither a larger pretrained model nor more upstream pretraining translates into better downstream monitoring performance.
  \item \textbf{We find a systematic bias in a common evaluation protocol.} In several settings, the pretrained model performs better in the early stage, but the randomly initialized model catches up after longer training~\cite{he2019}. The usual practice in related work of training all models with the same low learning rate and the fixed number of steps therefore distorts the comparison: a fixed step budget consistently favors pretrained models, while using a common learning rate can bias the measured gain depending on the model\cite{qiu2026}. A fair evaluation of pretraining requires both kinds of model to be adequately trained.
\end{enumerate}

\section{Related Work}

\subsection{Paradigm of Pretraining and Fine-tuning}
Pretraining and fine-tuning is a two-stage learning paradigm. A model is first pretrained on a large amount of data with a self-supervised objective that needs no manual labels. The pretrained model is then fine-tuned on a downstream task with a comparatively small amount of labeled data. This paradigm has become dominant in many fields, such as natural language processing~\cite{devlin2019,radford2019}, computer vision~\cite{dosovitskiy2021,he2022mae} and speech processing~\cite{baevski2020,radford2023whisper}. These models that are pretrained on broad data and can be adapted to many downstream tasks are now commonly called foundation models~\cite{bommasani2021}. Their success has also spread to scientific data such as protein sequences~\cite{lin2023esm}, Earth system~\cite{bodnar2025} and general time series~\cite{ansari2024chronos,goswami2024moment}.

However, how much of this success is due to pretraining itself has been questioned repeatedly. He et al.~\cite{he2019} showed that image models trained from random initialization can match their pretrained counterparts when they are trained long enough, so that pretraining mainly speeds up training and helps when labeled data are scarce. Similar observations were made in other settings~\cite{zoph2020,raghu2019}. And empirical studies of this kind have also been conducted for other fields, such as remote sensing imagery~\cite{wang2023rsp}. These studies show that the benefit of pretraining must be measured against a properly trained model without pretraining, and that it depends on the downstream data. However, no comparable study exists for seismic monitoring so far.

Pretrained models have also been transferred to data types other than the one they were pretrained on. Models pretrained on language have been applied to images, protein sequences and time series~\cite{lu2022,zhou2023,jin2024timellm,shen2023orca}, and SeisMoLLM~\cite{wang2026seismollm} brought this idea to seismic monitoring. However, whether the benefit of such cross-modal transfer truly comes from the pretrained weights is still under debate. Some studies found that removing or randomly re-initializing the language model does not reduce performance on time series tasks~\cite{tan2024,zheng2025}, whereas others reported clear gains in a larger-scale evaluation~\cite{qiu2026}. Our study examines this question for seismic monitoring, and compares pretraining on seismic waveforms and on other modalities in the same controlled setting.

\subsection{Explorations towards Seismic Monitoring Foundation Models}
Several recent works have moved toward a foundation model for seismic monitoring, although they follow the paradigm above to different degrees.

Some models are described as foundation models but still rely on manual labels in their first training stage. SeisT~\cite{li2024seist} is a general network design for several monitoring tasks that is trained with labels for each task and has no pretraining stage. PRIME-DP~\cite{yu2024primedp} and its successor SeismicXM~\cite{cai2026seismicxm} are trained on analyst annotations from the Chinese national network. SeisCLIP~\cite{si2024seisclip} is pretrained by matching waveform spectra with catalog information, using the global STEAD dataset~\cite{stead} alone. The dependence on labels limits both the amount of data these models can use and the generality of what they learn.

Other works pretrain on seismic waveforms without labels, which is closer to the paradigm. SeisLM~\cite{liu2024seislm} is pretrained on the waveforms of eight public datasets and then fine-tuned for detection, phase picking and event classification. U-Trans~\cite{saad2026utrans} is pretrained on waveforms from three datasets by learning to restore corrupted waveforms. Its learned features are then provided to existing task-specific networks for phase picking, location, magnitude estimation and polarity classification. Laurenti et al.~\cite{laurenti2026glorified} compared several pretraining objectives on the same model. The results showed that each objective helps some downstream tasks but not others, and that no pretrained model excels at all tasks. Therefore, it was concluded that while current seismic pretrained models provide useful features for particular tasks, they still lack the cross-task versatility expected of foundation models. In all these cases, the amount of pretraining data is limited to a few million waveforms from existing labeled datasets, which is far below the scale of foundation models in other fields.

A third group avoids seismic pretraining by borrowing models pretrained on other data. SeisMoLLM~\cite{wang2026seismollm} takes a large language model pretrained on text, and keeps most of its weights frozen. Only a small part of the model is fine-tuned for five monitoring tasks. It also achieves strong results when only a small part of the training data is used. Laurenti et al.~\cite{laurenti2026audio} used a model pretrained for audio compression and fine-tuned it on seismic waveforms, which also outperforms task-specific models on multiple tasks. These results demonstrate that borrowing pretraining from other modalities could be a promising alternative to in-modality pretraining on seismic waveforms.

Overall, existing models either depend on labels, are pretrained at limited scale, or inherit their weights from another modality. All of them are still in the early stage and cannot be regarded as a well-developed foundation model. Moreover, the contribution of pretraining itself has rarely been isolated, since a comparison with a randomly initialized model of the same architecture appears in only a few of these works and under a few conditions. This is the gap our study addresses.

\subsection{Strategies to Adapt Pretrained Models}
\label{sec:rw-adapt}
A pretrained model can be adapted to a downstream task in different ways, which mainly differ in how much of the model is updated. Since the choice of method can impact how much pretraining helps, our study covers the three main categories.

The first category keeps the pretrained model frozen and trains only small input and output layers that connect the new data to it~\cite{lu2022,zhou2023}. For data from a different modality, the input layer is often designed to map the new data into the representation space of the pretrained model~\cite{yang2021v2s,jin2024timellm}. Because the pretrained weights are untouched, this category tests most directly whether they are useful for the new data.

The second category is parameter-efficient fine-tuning. It also keeps the pretrained weights frozen, but trains a small number of additional parameters inside the model~\cite{houlsby2019,li2021prefix,hu2022lora}. Low-rank adaptation (LoRA)~\cite{hu2022lora} is the most widely used method of this kind and has been applied to time series~\cite{liu2025calf,chang2025llm4ts} and seismic monitoring~\cite{wang2026seismollm}. Some works additionally provide the model with a text description of the data as a prefix to the input~\cite{jin2024timellm,liu2024unitime}. This gives the model background information in its pretrained language and helps it to make better use of its pretrained knowledge.

The third category updates all the weights of the model. Direct full fine-tuning is the standard practice when the downstream data are of the same type as the pretraining data~\cite{devlin2019,liu2024seislm}. For cross-modal transfer, an intermediate step is often added before fine-tuning to bring the new data and the pretrained model closer, either by aligning the distribution of the input features with that of the original modality~\cite{shen2023orca} or by first adapting the model to the new data without labels~\cite{bian2024allm4ts,chang2025llm4ts}.

The five adaptation methods in our study cover all three categories: one with a frozen model and input alignment, two based on LoRA, and two that update the full model, with and without an intermediate step. Their details are given in Section~\ref{sec:method}.

\section{Methodology}
\label{sec:method}

Our goal is to determine whether pretraining is effective for seismic monitoring; improving the model architecture is not part of this goal. We therefore keep the same overall model design in all experiments, except for some detail changes that are unavoidable when switching the pretrained foundation model (PFM). Previous studies indicate that whether pretraining appears beneficial depends on four key factors: the downstream data, the adaptation method, the PFM backbone, and the training hyperparameters. These factors do not act independently. For example, the amount of downstream data and the training length decide whether a model trained from scratch can catch up~\cite{he2019}, a learning rate that suits only one side biases the comparison~\cite{rothermel2021}, and the benefit reported for language models on time series also depends on both the adaptation strategy and the evaluation data~\cite{qiu2026}. The effect of one factor changes according to the settings of the others, which we refer to as 'factor coupling'. Due to this coupling, conclusions obtained in one setting may not hold in another, so a systematic evaluation must consider all four factors together.

This coupling also makes a complete evaluation impractical, as training models under every combination of the four factors would necessitate far more runs than we can afford. Therefore, we decompose the evaluation, examining the factors step by step instead of all at once. The downstream data is the exception. Every step is performed at all data levels, since existing studies indicate that the data significantly affects conclusions about pretraining~\cite{he2019,liu2024seislm}. The other three factors are examined in the following order. We select the training hyperparameters first to ensure that all the models in the later comparisons are well trained. This step uses one representative PFM and a few representative adaptation methods. Second, with the selected hyperparameters and the same PFM, we compare all adaptation methods. Third, we replace the PFM with other backbones under the settings established above. The backbone comes last because we assume that it mainly affects a model's absolute performance and has less influence on the relative comparison between pretraining and random initialization. The experiments on other backbones then test this assumption. The rest of this section provides further details on the data, model architecture, adaptation methods, PFM backbones and training settings.

\subsection{Data Levels}
\label{sec:data}

We train models at four data levels, named 5\%, 25\%, full and mixed, which are summarized in Table~\ref{tab:data}. The levels vary along two dimensions: the amount of labeled downstream data and the extent to which the test data differ from the training data in terms of their distribution.

\begin{table}[!t]
\caption{Training data levels and their test sets. Counts are numbers of three-component waveforms.}
\label{tab:data}
\centering
\footnotesize
\setlength{\tabcolsep}{3.8pt}
\begin{tabular}{clcll}
\hline
Level & Training data & Size & Test data & Size \\
\hline
5\% & 5\% INSTANCE & 56521 & INSTANCE test set & 15001 \\
25\% & 25\% INSTANCE & 281786 & INSTANCE test set & 15001 \\
Full & INSTANCE training set & 1129238 & INSTANCE test set & 15001 \\
Mixed & \makecell[l]{CEED, STEAD, \\TXED, PNW, ETHZ} & 1129246 & \makecell[l]{CWA, OBS, CREW, \\PiSDL, Iquique} & 10920 \\
\hline
\end{tabular}
\end{table}

\textit{1) In-distribution levels:} The 5\%, 25\% and full levels are built on INSTANCE~\cite{michelini2021instance}, a dataset of earthquake waveforms recorded by Italian seismic networks. We use all of its earthquake waveforms, about 1.16 million from 631 stations, and apply no selection by magnitude, distance or signal quality. The data are split by event, so all waveforms of one earthquake belong to the same subset and no test earthquake is seen during training. The validation and test sets each hold about 15,000 waveforms from about 700 events. The remaining 1,129,238 waveforms from 52,619 events form the full training set. The 5\% and 25\% levels are nested subsets of it and are also drawn by event, so every event in the 5\% subset is also in the 25\% subset. All three levels share the same validation and test sets.

\textit{2) Mixed level:} The mixed level is trained on a pool of five datasets from different regions: CEED from California~\cite{zhu2025ceed}, the global STEAD~\cite{stead}, TXED from Texas~\cite{chen2024txed}, the Pacific Northwest dataset~\cite{ni2023pnw} and the Swiss ETHZ dataset~\cite{ethz,woollam2022seisbench}. Each dataset is split by event. To prevent data duplication, we exclude from STEAD any waveforms recorded in regions or at stations represented by the other members or by INSTANCE. Each member contributes in proportion to the square root of its size, so the largest dataset does not dominate the pool. The resulting pool contains 1,129,246 training waveforms, matching the full INSTANCE training set. This guarantees that the only difference between the full and mixed levels is the composition of the training data, not its size. Models trained on the mixed pool are tested directly on other five unseen datasets directly, without any further training. These are CWA from Taiwan~\cite{tang2024cwa}, the induced-seismicity dataset PiSDL~\cite{pisdl}, Iquique from northern Chile~\cite{woollam2019iquique}, OBS from the
ocean-bottom recordings offshore Alaska~\cite{bornstein2024pickblue}, and CREW, a global dataset of regional-distance waveforms~\cite{aguilar2024crew}. Together they provide 10,920 test waveforms.

Taken together, these settings differ in how far the test data are from the training data. At the 5\%, 25\% and full levels, the test events are new but come from the same region, and nearly all test waveforms are recorded at stations that also appear in the training data. These levels measure in-distribution performance, with labels that range from scarce at the 5\% level to plentiful at the full level. At the mixed level, the unseen test datasets differ from the training pool in region, instrument type or distance range. For example, most CREW waveforms are recorded farther from the source than almost all waveforms in the pool, and the ocean-bottom and Taiwanese strong-motion recordings come from instruments that are rare in it. This level measures out-of-distribution generalization without any labels from the target data. In all settings, the waveforms have three components and a sampling rate of 100~Hz. The 5\%, 25\% and full levels use the full 120~s waveforms, while the mixed level and the comparisons that involve SeisLM use 60~s windows.

\subsection{Model Architecture}
\label{sec:arch}

\begin{figure*}[!t]
\centering
\includegraphics[width=0.95\textwidth]{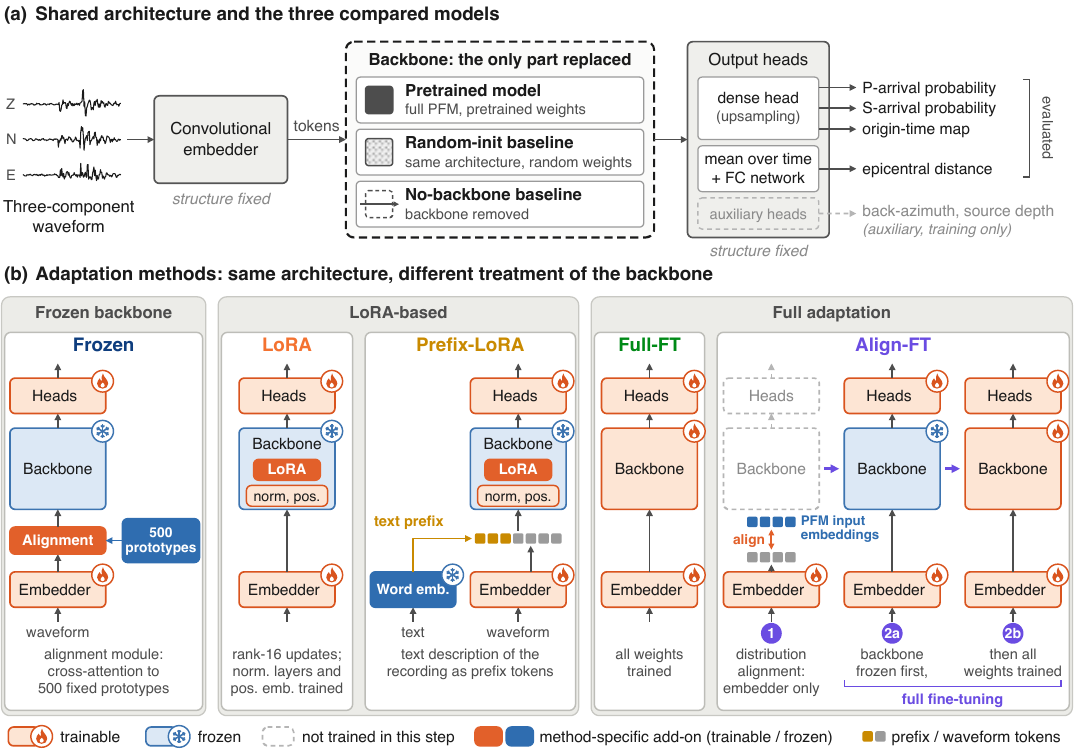}
\caption{Model framework and adaptation methods. (a) All models share one architecture: a convolutional embedder converts the three-component waveform into tokens, a Transformer backbone processes them, and the output heads predict the P- and S-arrival probabilities, the origin-time map and the epicentral distance. Back-azimuth and source depth are auxiliary outputs that are used in training only. The structure of the embedder and the heads is fixed, and only the backbone is replaced. Each pretrained model is compared with a random-init baseline, which has the same architecture with a randomly initialized backbone, and a no-backbone baseline, in which the embedder output is sent directly to the heads. (b) The five adaptation methods, grouped into three categories. The embedder and the heads are trained in every method, and the methods differ in how the backbone is treated. Frozen keeps the backbone frozen and inserts an alignment module, a cross-attention layer over 500 fixed prototypes. LoRA adds trainable low-rank updates of rank 16 to the frozen backbone weights and also trains the normalization layers and positional embeddings (norm, pos.). Prefix-LoRA additionally places a text description of the recording, embedded by the frozen word embedding table, in front of the waveform tokens. Full-FT trains all weights. Align-FT first trains the embedder alone to bring the distribution of the waveform tokens close to that of the PFM input embeddings (step 1), and then fine-tunes the full model, with the backbone frozen at first (step 2a) and all weights trained afterwards (step 2b). The random-init baseline is treated in the same way as the pretrained model in every method.}
\label{fig:method}
\end{figure*}

All models share one framework, which follows the simple and effective design of SeisMoLLM~\cite{wang2026seismollm}. It has three parts: a multi-scale convolutional embedder, a Transformer backbone from PFMs and multi-task output heads.
Fig.~\ref{fig:method} gives an overview of this architecture and of the five adaptation methods described in Section~\ref{sec:adapt}.

Note that every model in this work is a multi-task model. It takes a single-station waveform as input and jointly predicts the P- and S-phase arrival, the origin time of the earthquake and the epicentral distance.
In addition, back-azimuth and source depth are predicted as two auxiliary outputs during training, but they are excluded from our evaluation. For back-azimuth, the orientation of the sensors cannot be guaranteed at every station, which makes its labels unreliable. Its score also varies much more strongly between models than the scores of the other tasks, so it would dominate a combined score. Source depth is only weakly constrained by a single station.

\textit{1) Convolutional embedder:} The embedder converts the waveform into a sequence of tokens that the backbone can process. It consists of four multi-scale convolutional blocks. Each block applies four convolutions with different kernel sizes in parallel and merges their outputs, so that features at short and long time scales are captured together. The blocks reduce the temporal resolution by a factor of eight. Every eight consecutive feature frames are then merged into one patch, and a linear layer maps each patch to a token with the hidden size of the backbone. One token thus covers 0.64~s of waveform, and a 120~s waveform becomes 187 tokens.

\textit{2) Backbone:} The token sequence is passed through the Transformer layers of the PFM in place of its original input embeddings. The original input layer of the PFM, such as the word embedding table of a language model, is not used. The backbone keeps its own positional encoding and its own attention pattern, which is causal for decoder models and bidirectional for encoder models. However, unlike SeisMoLLM, which keeps only part of its PFM layers, we always use the full PFM with all its layers. Due to the aforementioned factor coupling, the impact of removing layers can vary between PFMs, adaptation methods, and data levels. Retaining a certain number of layers would then require its own experiments, but using the complete PFM avoids this.

\textit{3) Output heads:} The backbone output is sent to two kinds of heads. A dense head upsamples the token sequence back to the original sampling rate through four convolutional stages. It outputs three time series: the probability of a P arrival, the probability of an S arrival, and an origin-time map. Around each phase arrival, the origin-time map predicts the time elapsed since the earthquake origin. The origin time is then obtained by subtracting this predicted time from the picked arrival time. For the epicentral distance, the token sequence is averaged over time and passed through a small fully connected network that outputs the distance in kilometers. The two auxiliary outputs, back-azimuth and source depth, use heads of the same form. The phase probabilities are trained with a binary cross-entropy loss against Gaussian-shaped labels centered on the manual picks, and the other outputs are trained with a smooth L1 loss. Because these losses have very different magnitudes, each loss is divided by its own running average before they are summed, which keeps the tasks balanced during training.

\textit{4) What changes between models:} The structure of the embedder and the heads is fixed. Only the backbone is replaced, and the width of the layers connected to it follows its hidden size. There is one exception, made in order to use a PFM in the way it was pretrained: SeisLM is applied to the raw waveform with its own convolutional feature extractor. Its output heads are unchanged.

\textit{5) Reference baselines:} Each pretrained model is compared with two baselines. The first, called the random-init baseline, has exactly the same architecture, but its backbone is randomly initialized instead of loaded from the pretrained weights. All other parts start from identical initial values in the two models. The random backbone is also treated in the same way as the pretrained one under every adaptation method. Where the pretrained backbone is frozen, the random backbone stays frozen at its initial values, and where the pretrained backbone is trained, the random one is trained as well. The difference between the two models therefore measures the contribution of the pretrained weights. The second, called the no-backbone baseline, removes the backbone entirely and sends the embedder output directly to the heads. It shows what the embedder and the heads achieve on their own. Without it, a pretrained model that outperforms a small task-specific network could owe its advantage simply to the added Transformer layers. With both baselines, the gain of a pretrained model over the no-backbone baseline is split into two parts: the part that comes from adding the backbone architecture, given by the random-init baseline, and the part that comes from the pretrained weights. Only the second part can be attributed to pretraining.

\subsection{Adaptation Methods}
\label{sec:adapt}

We implement five adaptation methods, which cover the three categories introduced in Section~\ref{sec:rw-adapt}.
In all of them, the embedder and the output heads are trained. The methods differ in how the backbone is treated. Each method is given a short name, shown in parentheses below, which is used in the rest of the paper. Frozen belongs to the frozen-backbone category, LoRA and Prefix-LoRA to parameter-efficient fine-tuning, and Full-FT and Align-FT to the category that updates all weights.

\textit{1) Frozen backbone with embedding alignment (Frozen):} The backbone is completely frozen. Following Time-LLM~\cite{jin2024timellm}, an alignment module is inserted between the embedder and the backbone. The module is a single cross-attention layer. Each waveform token attends to a fixed set of 500 prototype vectors and is replaced by a weighted combination of them. The prototypes summarize the input embeddings of the PFM. For a language model, they are derived from its word embeddings by principal component analysis. The backbone thus receives inputs that lie in the space it was pretrained on.

\textit{2) LoRA:} The pretrained weight matrices are frozen. In parallel to each of them, LoRA~\cite{hu2022lora} adds a trainable update that is written as the product of two small matrices of rank 16. The output of a layer is then the sum of the frozen original and this low-rank update, so the behavior of the backbone can be adjusted by training only the small matrices. The normalization layers and positional embeddings of the backbone are also trained, as in SeisMoLLM~\cite{wang2026seismollm}. Only a small share of all parameters is trained in this way: about 7\% for GPT-2 and between 5\% and 12\% for the other backbones of similar size. The share is 2\% for the largest backbone and 17\% for the smallest.

\textit{3) Text prefix with LoRA (Prefix-LoRA):} This method adds a text description of the input to the LoRA method above~\cite{jin2024timellm,liu2024unitime}. The description states the dataset, network, station, instrument type, sampling rate, signal-to-noise ratio and amplitude statistics of the waveform. The description is processed in the same way as the text input of a language model. It is split into tokens by the tokenizer of the PFM and converted to embeddings by its word embedding table, which stays frozen. These embeddings are placed in front of the waveform tokens, and everything else is identical to LoRA. The method tests whether a language model can use its knowledge of text to interpret background information about a recording. It is therefore applied to the language models.

\textit{4) Full fine-tuning (Full-FT):} All backbone weights are trained together with the embedder and the heads, without any additional step.

\textit{5) Distribution alignment, then full fine-tuning (Align-FT):} Following ORCA~\cite{shen2023orca}, the embedder is first trained alone, so that the distribution of the waveform tokens moves closer to the distribution of the input embeddings that the PFM was pretrained on, which are word embeddings for a language model. The supervised training then follows a two-phase schedule~\cite{kumar2022lpft}. The backbone is kept frozen until the validation score stops improving, and after that all weights are trained until convergence. Both steps serve the same purpose. Before any pretrained weight is changed, the output of the embedder is brought as close as possible to the inputs that the PFM is used to, so that as much as possible of what it learned in pretraining is transferred.

The random-init baseline follows exactly the same procedure as the pretrained model in every method, including the additional stage of Align-FT. The components taken from the pretrained model outside the backbone, namely the prototypes in Frozen and the word embeddings in Prefix-LoRA, are kept identical in both models. The backbone weights are thus the only difference between the two.

\subsection{PFM Backbones}
\label{sec:backbones}

Table~\ref{tab:backbones} lists the PFM backbones used in this study, grouped by their pretraining modality.

\begin{table}[!t]
\caption{PFM backbones. Type: Dec = decoder (causal attention), Enc = encoder (bidirectional attention). Layers and width refer to the part used as the backbone. L / d: number of layers and width. Params: parameters of this part in millions, without the original input embeddings of the PFM.}
\label{tab:backbones}
\centering
\footnotesize
\setlength{\tabcolsep}{2.5pt}
\begin{tabular}{@{}lllrr@{}}
\hline
Model & Data & Type & L / d & Params \\
\hline
GPT-2 small~\cite{radford2019} & Text & Dec & 12 / 768 & 86 \\
Ettin decoder 150M~\cite{weller2025ettin} & Text & Dec & 22 / 768 & 110 \\
Ettin encoder 150M~\cite{weller2025ettin} & Text & Enc & 22 / 768 & 110 \\
Ettin encoder 32M~\cite{weller2025ettin} & Text & Enc & 10 / 384 & 13 \\
Ettin encoder 1B~\cite{weller2025ettin} & Text & Enc & 28 / 1792 & 938 \\
wav2vec 2.0 base~\cite{baevski2020} & Speech & Enc & 12 / 768 & 90 \\
MOMENT base~\cite{goswami2024moment} & Time series & Enc & 12 / 768 & 85 \\
SeisLM large~\cite{liu2024seislm} & Seismic & Enc & 12 / 768 & 90 \\
\hline
\end{tabular}
\end{table}

\textit{1) Language models:} Most of our experiments are carried out on language models, for three reasons. First, they are the most mature PFMs, and openly released model families provide controlled variants that no seismic model currently offers, such as Ettin models that differ only in architecture type, in size or in the amount of pretraining~\cite{weller2025ettin}. Second, most methods for adapting a PFM to another modality were developed for language models, so all five adaptation methods can be applied to them directly. Third, a model pretrained on text cannot have seen any seismic data, which rules out any overlap between the pretraining data and our test sets. In addition, the earlier evidence that pretraining benefits seismic monitoring was obtained with a language model~\cite{wang2026seismollm}.

GPT-2 small~\cite{radford2019} is our representative PFM for the first two steps described at the beginning of this section. It is a decoder model with 12 layers and 124 million parameters, and it is the backbone used in SeisMoLLM and in many cross-modal studies~\cite{lu2022,zhou2023,jin2024timellm}.

The Ettin family~\cite{weller2025ettin} is our second main group of backbones. Ettin provides pairs of encoder and decoder models that have the same architecture and are pretrained on the same data with the same procedure. The two models of a pair differ only in their attention pattern and pretraining objective: the encoder attends in both directions and is pretrained to recover masked words, while the decoder attends only to the past and is pretrained to predict the next word. This allows a fair comparison between encoder and decoder backbones, which is otherwise confounded by differences in data and training. We use the 150M pair for this comparison. Ettin is also released in several sizes and with intermediate checkpoints saved during pretraining. We use the encoders with 32 million, 150 million and 1 billion parameters to study the effect of model size, and an intermediate checkpoint of the 150M encoder, taken after about one quarter of its pretraining, to study the effect of the amount of pretraining.

\textit{2) Seismic model:} SeisLM~\cite{liu2024seislm} represents pretraining on seismic waveforms. We use its largest version, which has 12 layers and 90.7 million parameters, and adapt it with the same output heads and training settings as the other models. Because INSTANCE is part of the pretraining data of SeisLM, we evaluate SeisLM only on the test waveforms that were not included in its pretraining.

\textit{3) Models of other modalities:} To compare pretraining sources more broadly, we include one encoder pretrained on speech, wav2vec~2.0~\cite{baevski2020}, and one pretrained on general time series, MOMENT~\cite{goswami2024moment}. Both models have similar depth and width to the language models above, and each of them is compared with its own randomly initialized counterpart. Like the language models, they receive the tokens of our embedder in place of their original inputs. To limit the cost, the comparisons across model size, amount of pretraining and pretraining modality are carried out with two representative adaptation methods, Frozen and LoRA. The comparisons of model size and amount of pretraining use the 5\% level, and the two models of other modalities are trained at the 5\% level.

\subsection{Training Settings}
\label{sec:training}

\textit{1) Optimization:} All models are trained with the AdamW optimizer~\cite{loshchilov2019adamw} with a weight decay of 0.01 and a batch size of 640. A consistent learning rate is used for all trainable parameters of a model. Standard waveform augmentations are applied during training, including time shifts, added noise, and dropped components.

\textit{2) Training schedule:} A fixed number of training steps can end the training before a model has converged, and models with different initializations converge at different speeds. We therefore let every model train until it converges. The learning rate is increased linearly during the first 7,200 steps and is then held constant. The model is evaluated on the validation set every 500 steps. Training continues until the validation score has not improved for 10 consecutive evaluations, with a minimum of 24,000 steps and a maximum of 144,000 steps. After that, the learning rate is decreased linearly to one tenth of its value over an additional 15\% of the steps taken so far. We report the model at the end of this final phase rather than the checkpoint with the best validation score, so that the reported result does not depend on fluctuations of the validation score.

\textit{3) Learning rate selection:} The learning rate is the first of the four factors to be settled, because every later comparison relies on well-trained models. This step is carried out on GPT-2, our representative PFM, at each of the 5\%, 25\% and full levels, with one representative method from each adaptation category: Frozen, LoRA and Full-FT. In each case, both the pretrained model and the random-init baseline are trained with two commonly used learning rates, first $3\times10^{-4}$ and then $1\times10^{-4}$. The learning rate that both models prefer is then used for all methods of that category at that level. If either model fails to converge at the selected value, both are moved to the lower one. This coarse search is not meant to tune each model exhaustively, but to make sure that both models are trained at a learning rate that suits them. Table~\ref{tab:lr} lists the resulting learning rates. The mixed level has the same training size as the full level and uses the same values. For the Ettin models, we observed that the randomly initialized models are unstable at $3\times10^{-4}$, while the pretrained models perform better at this value. We therefore train pretrained Ettin models at $3\times10^{-4}$ and randomly initialized ones at $1\times10^{-4}$, so that each side is compared at the learning rate that suits it.

\begin{table}[!t]
\caption{Learning rates selected for GPT-2 at each data level.}
\label{tab:lr}
\centering
\begin{tabular}{lccc}
\hline
Adaptation category & 5\% & 25\% & Full \\
\hline
Frozen backbone & $3\times10^{-4}$ & $1\times10^{-4}$ & $1\times10^{-4}$ \\
LoRA-based & $3\times10^{-4}$ & $3\times10^{-4}$ & $3\times10^{-4}$ \\
Full adaptation & $1\times10^{-4}$ & $3\times10^{-4}$ & $3\times10^{-4}$ \\
\hline
\end{tabular}
\end{table}

\textit{4) Evaluation metrics:} Phase picking is evaluated by the F1 score, where a predicted arrival counts as correct if it lies within 0.1~s of the manual pick. Origin time is evaluated by the fraction of waveforms with an error below 1~s and by the mean absolute error. Epicentral distance is evaluated by the mean absolute error (MAE) in kilometers and by the coefficient of determination ($R^2$). To summarize a model with one number, we use the sum of the P-picking F1, the S-picking F1, the origin-time accuracy and the distance $R^2$. All reported numbers are computed on the test sets. The validation score that controls the training schedule is the same sum with the back-azimuth $R^2$ added.

Taken together, the design described in this section is meant to ensure that neither side of a comparison is favored. The pretrained model and its random-init baseline have the same architecture, the same trainable parameters and the same initial values outside the backbone. Each of them is trained at a learning rate that suits it and until it converges. This avoids the bias that arises when all models share one low learning rate and a fixed number of steps. Such a setting suits pretrained models, which are usually fine-tuned with small learning rates and converge quickly, but it can stop randomly initialized models before they are fully trained. With these choices, the pretrained and random-init models are compared systematically and on equal terms, which is the basis for our conclusions on the effectiveness of pretraining and for the other findings of this study.

\section{Results}
\label{sec:results}

We report the results in four parts. Section~\ref{sec:res-when} uses GPT-2 as the representative PFM and examines when pretraining helps, across the five adaptation methods and the four data levels. This is the core result of the paper. Section~\ref{sec:res-pfms} extends the same comparison to other PFMs, including a seismic pretrained model, models of other modalities and models of different sizes and amounts of pretraining, to show how these three factors affect the gain. Section~\ref{sec:res-arch} turns to the macro-architecture of the model: the contribution of the backbone itself and the difference between encoders and decoders, both of which are compared with the pretraining gain. Section~\ref{sec:res-protocol} examines how the learning rate and the number of training steps in the evaluation protocol affect the conclusions.

Unless stated otherwise, the score reported below is the sum of the four task metrics: P-picking F1, S-picking F1, origin-time accuracy and distance R$^2$. Its maximum is 4. We call the difference in score between a pretrained model and its random-init baseline, that is, the randomly initialized model of the same architecture trained under the same setting, the pretraining gain (hereafter, the gain). A positive gain means that the pretrained weights provide something that random initialization does not. A gain near zero means that the performance is fully explained by the architecture and the downstream training.

\subsection{When Does Pretraining Help?}
\label{sec:res-when}

\begin{figure*}[!t]
\centering
\includegraphics[width=0.88\textwidth]{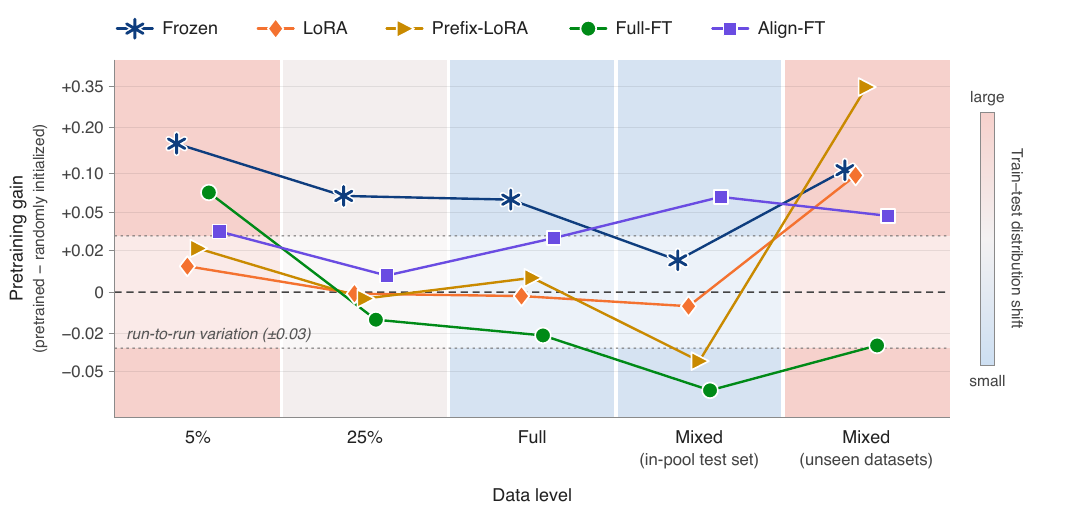}
\caption{Pretraining gain of GPT-2 for the five adaptation methods at each data level. The gain is the score of the pretrained model minus the score of the randomly initialized model trained under the same setting, where the score is the sum of the four task metrics (P-picking F1, S-picking F1, origin-time accuracy and distance R$^2$) on the test split. Each marker and line is one adaptation method. The mixed level is shown in two columns: the mean over the test sets of the five pool datasets (in-pool) and the mean over the five unseen datasets. The dashed line marks zero gain, and the dotted lines at $\pm 0.03$ mark the run-to-run variation of a gain. The vertical axis is linear near zero and compressed for larger values. The background color indicates the train--test distribution shift of each column.}
\label{fig:gain}
\end{figure*}

Fig.~\ref{fig:gain} shows the gain of GPT-2 for the five adaptation methods at each data level, and Table~\ref{tab:gpt2_all} in the appendix lists the full scores. The mixed level is shown in two columns, one for the test set of the training pool and one for the five unseen datasets. The background color indicates how far the test data are from the training data. We analyze the gain first by data level and then by adaptation method.

\subsubsection{Gain at different data levels}

We first look at the overall size of the gain at each data level, without separating the five methods (Fig.~\ref{fig:gain}).

At the three in-distribution levels, the gain shrinks quickly as the downstream labels increase. The 5\% level represents the case of scarce labels: the training samples cover the test distribution only sparsely, and most test waveforms have no close counterpart in the training set. Here the pretrained model scores at least as high as the randomly initialized model under all five methods. It clearly outperforms the randomly initialized model under Frozen, Full-FT and Align-FT, with a gain of up to 0.158, and is on par with it under LoRA and Prefix-LoRA. This is the in-distribution level where pretraining helps most broadly. It also agrees with the common understanding that the general representations learned in pretraining help a model generalize when downstream supervision is insufficient. At the 25\% level, the training samples cover the test distribution much better. Under the four methods that train the backbone, the two models differ by no more than 0.012, and the pretrained model remains better only under Frozen. Once the backbone is adequately trained, this amount of labels can largely replace what the pretrained representations provide. At the full level, all labels are used, and the test data lie almost entirely within the coverage of the training data. The pretrained model no longer has a consistent advantage: under LoRA, Prefix-LoRA and Full-FT the two models differ by no more than 0.021, and under Full-FT the randomly initialized model scores slightly higher. A gain remains only under Frozen and, to a smaller extent, under Align-FT, where it comes almost entirely from origin time. The gain thus shrinks as more downstream labels become available, and with all labels and an adequately trained backbone, a randomly initialized model reaches the same performance as the pretrained one.

The mixed level has the same amount of training data as the full level, but the data come from a pool of five datasets, and testing covers two cases. The test set of the pool follows the same distribution as the training data, so it is an in-distribution setting with sufficient supervision, essentially the same as the full level. Here the pretrained model has no consistent advantage, which further confirms the full-level result, now on a pool of several datasets. The five unseen datasets come from regions and instrument types that are absent from training, so they form a true out-of-distribution setting. On these datasets the pretrained model outperforms the randomly initialized one under four of the five methods, with mean gains ranging from 0.047 under Align-FT to 0.348 under Prefix-LoRA. Under Full-FT the two models are on par. We also evaluated the models at 24,000 steps, at 48,000 steps and at the end of training. Under these four methods the pretrained model leads at all three points, so its advantage does not depend on where training stops. With equally abundant labels, pretrained weights improve generalization to unseen datasets. This echoes the 5\% level: in both cases the downstream training data do not cover the test data, and the ability to generalize to such data is what pretraining provides. Table~\ref{tab:gpt2_unseen} in the appendix lists the gain on each unseen dataset. The advantage is not limited to one dataset or one method. With a frozen backbone, the pretrained model clearly outperforms on four of the five datasets. With a trainable backbone, the gain concentrates on the two datasets that differ most from the training pool. On OBS, which is recorded by ocean-bottom seismometers, the gains of LoRA and Align-FT are 0.371 and 0.167, more than three times their means over the five datasets. On CREW, which consists mainly of regional-distance records with epicentral distances far beyond those of the pool, both gains are also above their means. The further a dataset is from the training distribution, the larger the advantage of pretraining.

To find where this gain comes from, we break it down by task and by epicentral distance. The main difference between the unseen datasets and the training pool is that their records are more distant. In the pool, 95\% of the waveforms have an epicentral distance below 134~km. In the unseen datasets, 39\% of the waveforms on average exceed this distance, and the share reaches 82\% in CREW and 51\% in OBS. With a trainable backbone, the gain appears almost entirely in epicentral distance estimation: distance R$^2$ accounts for about 98\% of the mean LoRA gain. This is expected. In phase picking, the model still locates an arrival on the waveform, so its output stays within the range seen in training even for waveforms from unseen datasets. Estimating the epicentral distance is different: for distances beyond the training range, the model must extrapolate to values that it never produced during training, which is out-of-distribution generalization in the full sense. The pattern becomes clearer when the test waveforms are split at 134~km into those inside and outside the training range (Fig.~\ref{fig:dist}; Table~\ref{tab:dist_err} in the appendix). Inside the range, the distance errors of the pretrained and randomly initialized models differ by no more than about 3~km. Outside the range, both models tend to underestimate the distance, but the pretrained model has the smaller error. This holds on all five unseen datasets. Across the 20 combinations of four methods (all except Full-FT) and five datasets, the pretrained model has the lower mean error on out-of-range waveforms in 18 and the same error in one. Under LoRA, for example, pretraining reduces the out-of-range error on OBS from 79.0~km to 56.9~km, a reduction of 28\%. The reduction is similar in other cases: 24\% under LoRA on PiSDL, and 23\% and 24\% under Frozen on CWA and Iquique. The generalization advantage of pretraining lies mainly in extrapolation: when the regression target falls outside the coverage of the training data, the pretrained backbone extrapolates better.

\begin{figure*}[!t]
\centering
\includegraphics[width=0.93\textwidth]{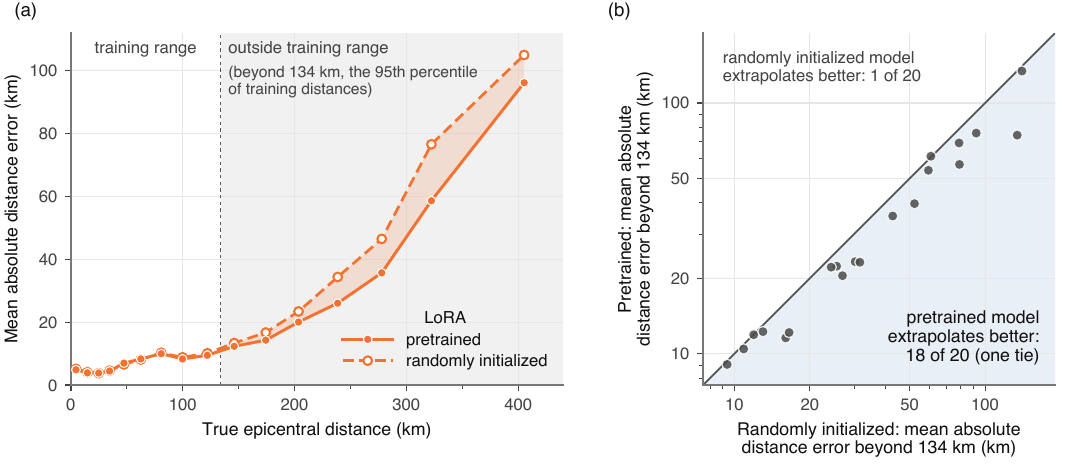}
\caption{The pretraining gain on unseen datasets comes from extrapolating epicentral distance beyond the training range. Models are trained at the mixed level and tested on the five unseen datasets (CWA, PiSDL, Iquique, OBS, and CREW; 10\,920 test waveforms, of which 3\,959 lie beyond 134~km, the 95th percentile of the epicentral distances in the training pool). (a)~Mean absolute error of the estimated epicentral distance as a function of the true epicentral distance for the pretrained (solid line, filled markers) and the randomly initialized (dashed line, hollow markers) LoRA models, pooled over the five unseen datasets. Each marker is one distance bin, plotted at the mean true distance of its waveforms; the last bin collects all waveforms beyond 350~km. The two models are on par inside the training range and separate outside it (shaded). (b)~Mean absolute distance error on the waveforms beyond 134~km for each of the 20 combinations of method and unseen dataset: randomly initialized model on the horizontal axis, pretrained model on the vertical axis, both on logarithmic scales. Points below the diagonal (shaded) are cases in which the pretrained model extrapolates better; this holds for 18 of the 20 combinations, with one tie (Align-FT on CWA) and one exception (Prefix-LoRA on PiSDL, which has only 24 waveforms beyond 134~km). Points are not distinguished by method or dataset because the panel is meant to show on which side of the diagonal the 20 combinations fall; the individual values are listed in Table~\ref{tab:dist_err}.}
\label{fig:dist}
\end{figure*}

Across the four levels, the gain depends on how well the downstream supervision covers the test target. The more sufficient the supervision, the smaller the gain, until it vanishes. When the test target falls outside the coverage of the training data, the gain reappears as better generalization, and it grows with the gap between the training and test distributions.

\subsubsection{Gain under different adaptation methods}

The gain also depends on how many backbone parameters take part in downstream training, and in what way. We go through the three categories of adaptation methods introduced in Section~\ref{sec:method}, focusing on the representative method of each.

\textit{Frozen-backbone methods.} Frozen keeps the backbone completely frozen and trains only the embedder, the alignment module and the output heads. The downstream data must be mapped into the existing representation space of the backbone before they can be used. What the model learned in pretraining is therefore fully preserved, and this method shows most directly the advantage of pretrained weights over random ones. Indeed, the pretrained model outperforms the randomly initialized one at all three in-distribution levels, with a gain that decreases from 0.158 at the 5\% level to 0.064 at the full level. The gain comes mainly from epicentral distance estimation: at the 5\% level, the pretrained model reduces the mean absolute distance error by 38\%, from 14.7~km to 9.1~km. Weights pretrained on language do contain information that is useful for seismic waveforms and that frozen random weights cannot supply. The same advantage is present on the unseen datasets of the mixed level. However, freezing is not the best way to use this information. At every level, the frozen pretrained model scores below a randomly initialized model whose backbone is trainable. Compared with the randomly initialized LoRA model, it scores 0.05--0.12 lower at the three in-distribution levels and 0.40 lower on the unseen datasets of the mixed level. Keeping a pretrained backbone frozen is therefore not worthwhile: even without pretrained weights, a model whose backbone is trained achieves a better score.

\textit{LoRA-based methods.} Once the backbone can be tuned through LoRA, the two models differ by no more than 0.011 at the three in-distribution levels. LoRA trains only about 7\% of all parameters, and this is already enough for the randomly initialized model to catch up. Even at the 5\% level, where labels are scarcest, the gains of LoRA and Prefix-LoRA are less than one third of the Full-FT gain. When labels are scarce, full fine-tuning may therefore make better use of pretrained weights than low-rank adaptation. Prefix-LoRA, in the same category, adds a text prefix that describes the recording, such as its dataset, network, station and instrument type. Its absolute score is clearly higher than that of LoRA, by about 0.16 at the full level. But the improvement appears equally on the pretrained and randomly initialized sides, so the gain does not grow. Only on the unseen datasets of the mixed level does the pretrained model clearly outperform under LoRA-based methods.

\textit{Full-adaptation methods.} Under Full-FT, the pretrained model is slightly better than the randomly initialized one only at the 5\% level, where the gain of 0.073 comes mainly from phase picking. At the 25\% and full levels the randomly initialized model scores slightly higher, by 0.012 and 0.021. The two models are also on par on the unseen datasets of the mixed level. Align-FT adds a distribution-alignment stage before full fine-tuning, which narrows the gap between seismic waveforms and the pretraining modality. At the 25\% and full levels, its gains are higher than those of Full-FT by 0.019 and 0.049, and its pretrained model also scores slightly above the pretrained model under Full-FT. On the unseen datasets of the mixed level, it yields a positive gain where Full-FT does not. Only at the 5\% level is its gain lower than that of Full-FT. Although modest, these differences suggest that a suitable adaptation method can help pretrained weights transfer better to seismic waveforms.

The value of pretraining is therefore conditional: it compensates for insufficient downstream supervision, but it does not raise the ceiling when supervision is sufficient. Pretrained weights bring a measurable benefit when downstream supervision is insufficient, that is, when labels are scarce or the backbone is frozen, and when the test target lies outside the training distribution. In the in-distribution setting with abundant labels and a trainable backbone, a randomly initialized model reaches the same performance after adequate training. We refer to this pattern as the ``conditional effectiveness'' of pretraining.

\subsection{Other Pretrained Models}
\label{sec:res-pfms}

The conclusions above were obtained with one language model. This section examines whether they depend on that choice. We compare different pretraining modalities, and then different model sizes and amounts of pretraining. To limit the computational cost, these comparisons use only the two representative methods, Frozen and LoRA.

\subsubsection{Pretraining modality}

Fig.~\ref{fig:pfms}a compares four PFMs at the 5\% level, and Table~\ref{tab:pfms} in the appendix lists their scores. They are pretrained on text (GPT-2 and the Ettin encoder), speech (wav2vec 2.0) and general time series (MOMENT).

\begin{figure*}[!t]
  \centering
  \includegraphics[width=0.94\textwidth]{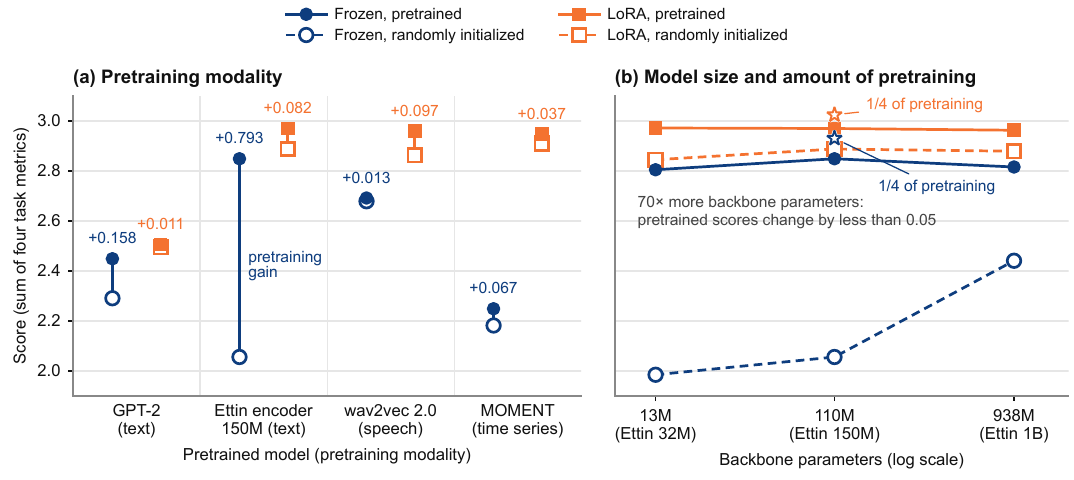}
  \caption{Scores of pretrained and randomly initialized models at the 5\% data level under the Frozen and LoRA
  adaptation methods. The score is the sum of four task metrics (maximum 4). Filled markers and solid lines denote
  pretrained models, hollow markers and dashed lines the randomly initialized models of the same architecture; the
  distance between the two is the pretraining gain, given by the numbers. (a) Models pretrained on different
  modalities. With a frozen backbone the gain ranges from $+0.013$ (wav2vec~2.0) to $+0.793$ (Ettin encoder) and is
  largest for the text models; under LoRA all gains lie between $+0.011$ and $+0.097$. (b) Ettin encoders of three
  sizes as a function of the number of backbone parameters. Stars mark the 150M encoder at one quarter of
  its pretraining; they are drawn slightly above the markers of the final checkpoint for visibility, and their
  scores are within 0.03 of those of the final checkpoint.
  The pretrained scores vary by less than 0.05 over a 70-fold range of backbone size, and the
  smaller Frozen gain of the largest model results from the higher score of its randomly initialized counterpart.}
  \label{fig:pfms}
\end{figure*}

The modalities differ mainly when the backbone is frozen. The Frozen gain ranges from +0.013 for wav2vec 2.0 to +0.793 for the Ettin encoder, a difference of more than an order of magnitude. The largest gains with a frozen backbone belong to the two language models, not to the speech or time-series model, whose pretraining data are closer in form to seismic waveforms. Pretraining data that resemble seismic waveforms more closely do not guarantee better transfer. Once the backbone is trained through LoRA, these differences largely disappear, and the gains of the four models all fall between +0.011 and +0.097. This is consistent with the conditional effectiveness of pretraining: the advantage seen with a frozen backbone does not persist once the backbone is trained. The pretraining modality thus affects where a frozen backbone starts, not the level that a model reaches after downstream training.

\subsubsection{Seismic pretrained model}

A natural question is whether pretraining within the same modality, on seismic waveforms, changes these conclusions. SeisLM is pretrained with self-supervision on several seismic datasets, and its pretraining data include INSTANCE. At the 5\% and 25\% levels, although only a few labels are used, SeisLM has already seen all waveforms of this dataset during pretraining. A gain measured there could come from pretraining itself or from this early exposure to the target data, and the two cannot be separated. We therefore compare SeisLM only at the full level, and only on test waveforms that its pretraining never saw. For the label-scarce case, existing work reports results that agree with this conditional pattern. Liu et al.~\cite{liu2024seislm} compare SeisLM with its randomly initialized counterpart at label fractions from 5\% to 100\% and report that the advantage of pretraining is clearest when labels are scarce. Laurenti et al.~\cite{laurenti2026glorified}, using frozen encoders, likewise report that pretrained seismic models are most advantageous when labels are fewest and do not outperform task-specific models when all labels are used.

As Table~\ref{tab:seislm} in the appendix shows, SeisLM behaves like the language models. The gain is 0.184 with a frozen backbone and falls to 0.043 under LoRA and 0.004 under Full-FT once the backbone is trainable. Even when the pretraining and downstream data share the same modality, and even the same region, the pretrained model has no advantage when labels are abundant. The conditional effectiveness of pretraining therefore holds across pretraining modalities and is not caused by the modality gap between language and seismic waveforms.

\subsubsection{Model size and amount of pretraining}

Finally, we examine whether a larger PFM or more pretraining leads to better downstream performance. These experiments use the Ettin encoders, a family of models that differ only in size or in the amount of pretraining, so that one factor can be varied at a time. They again use the two representative methods, Frozen and LoRA, at the 5\% level. This level has the lowest computational cost, and it is also where pretraining is most likely to yield a gain and thus to reveal the effect of the two factors.

The results are given in Fig.~\ref{fig:pfms}b and in Table~\ref{tab:pfms} in the appendix. The pretrained models of the three sizes score similarly, and the differences show no trend with size. The backbones differ by about 70 times in parameter count, while the downstream scores differ by no more than 0.05, that is, by less than 2\%. The gain does not grow with size either: the LoRA gain is largest for the smallest model, and the Frozen gain is smallest for the largest model, because its randomly initialized counterpart itself scores higher, not because the large pretrained model is worse. The amount of pretraining has no effect either. An intermediate checkpoint of the 150M encoder, taken one quarter of the way through the base pretraining phase (about 425 billion of 1.7 trillion tokens), scores within 0.03 of the final checkpoint under both methods. In the setting where pretraining is most likely to matter, neither a larger size nor more pretraining translates into better downstream performance. Simply scaling up the model and its pretraining does not necessarily improve seismic monitoring performance, and how to turn scale into downstream gains remains an open question.

In the two in-distribution cases of scarce and abundant labels, the conditional effectiveness of pretraining thus does not depend on the particular PFM. The differences between pretraining modalities appear mainly when the backbone is frozen and largely vanish once it is trainable. Seismic pretraining likewise gives no advantage when labels are abundant. Neither model size nor the amount of pretraining brings an improvement. The behavior of the other PFMs at the mixed level is left to future work.

\subsection{Effect of the Macro-Architecture}
\label{sec:res-arch}

The previous two sections compared two initializations of the same architecture. This section turns to the architecture itself. We first show the effect of adding a Transformer backbone, then compare encoder and decoder architectures, and finally compare these differences with the pretraining gain.

\subsubsection{Contribution of the backbone}

The last row of Table~\ref{tab:arch} gives the scores of the no-backbone baseline. Every model with a backbone scores clearly higher, and this improvement does not rely on pretrained weights: the randomly initialized GPT-2 under Full-FT scores 0.72, 0.57 and 0.56 above the no-backbone baseline at the 5\%, 25\% and full levels, an improvement of 24\% to 42\%. Adding a large Transformer backbone trained from scratch brings an architectural improvement far larger than the pretraining gain. This is why we always compare against the randomly initialized model of the same architecture. Otherwise, the contribution of the backbone itself would be mixed into the assessment of pretraining.

\subsubsection{Encoder versus decoder}

Ettin provides paired encoders and decoders. The two models of a pair share the same architecture, pretraining data and pretraining procedure, and differ only in their attention pattern and pretraining objective. This lets us compare the two architectures with the other factors controlled. We use the 150M pair, whose size is closest to the other PFMs in this paper, to answer two questions: whether the conditional effectiveness of pretraining holds for these two models, and how much the two architectures differ in downstream performance and why. The results are given in Table~\ref{tab:arch}.

\begin{table*}[!t]
\caption{Scores (pretrained / randomly initialized) and gains of the Ettin encoder and decoder (150M), GPT-2 and the no-backbone baseline. Full results are given in Table~\ref{tab:ettin_all} in the appendix.}
\label{tab:arch}
\centering
\footnotesize
\setlength{\tabcolsep}{6pt}
\begin{tabular}{llccc}
\hline
Model & Method & 5\% & 25\% & Full \\
\hline
Encoder & Frozen & 2.849 / 2.056 (+0.793) & 3.025 / 2.756 (+0.270) & 3.118 / 2.840 (+0.277) \\
Encoder & Full-FT & 2.903 / 2.825 (+0.078) & 3.125 / 3.096 (+0.029) & 3.257 / 3.246 (+0.011) \\
Decoder & Frozen & 2.423 / 2.078 (+0.345) & 2.599 / 2.439 (+0.160) & 2.676 / 2.483 (+0.193) \\
Decoder & Full-FT & 2.457 / 2.358 (+0.098) & 2.662 / 2.583 (+0.079) & 2.843 / 2.848 ($-$0.005) \\
GPT-2 & Full-FT & 2.514 / 2.442 (+0.073) & 2.739 / 2.751 ($-$0.012) & 2.828 / 2.849 ($-$0.021) \\
No backbone & --- & 1.718 & 2.183 & 2.289 \\
\hline
\end{tabular}
\end{table*}

The pattern of the gain matches Fig.~\ref{fig:gain} and further confirms the conditional effectiveness of pretraining. With a frozen backbone, both models show a clear gain at all levels. With a trainable backbone, the gain is small and positive at the 5\% level and vanishes as labels increase (Table~\ref{tab:arch}).

\begin{figure}[!t]
\centering
\includegraphics[width=\columnwidth]{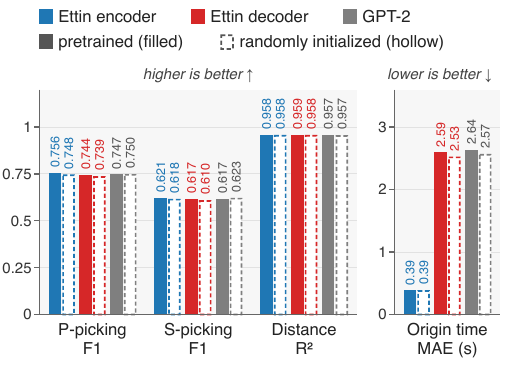}
\caption{Per-task test metrics of the three backbones under Full-FT at the full data level. Left: P-picking F1, S-picking F1 and distance R$^2$ on a common axis starting at zero (higher is better). Right: mean absolute error of the origin time in seconds, on a separate axis starting at zero (lower is better). Colors denote the backbone (Ettin encoder, Ettin decoder, GPT-2). Filled bars are pretrained models, and hollow dashed bars are randomly initialized models of the same architecture. The number above each bar is its value.}
\label{fig:origin}
\end{figure}

The difference in absolute performance between the two architectures, however, is far larger than the gain. Under Full-FT at the full level, the encoder scores 3.257, the decoder 2.843 and GPT-2, also a decoder, 2.828. A breakdown by task shows that this gap comes almost entirely from origin time estimation. The three models differ by no more than 0.012 in P-picking F1, S-picking F1 and distance R$^2$, whereas the mean absolute origin-time error is 0.39~s for the encoder and more than six times larger, 2.59~s and 2.64~s, for the two decoders (Fig.~\ref{fig:origin}). The randomly initialized encoder also reaches 0.39~s, while the randomly initialized decoder and GPT-2 give 2.53~s and 2.57~s. The advantage comes from the architecture, not from pretraining.

The attention pattern explains this difference. At every sample, the model predicts the time elapsed since the earthquake origin. In the evaluation, this output is read at the picked P and S arrivals, and the two resulting origin times are averaged. Estimating the origin time requires the difference between the S and P arrival times, and the S wave arrives after the P wave. Bidirectional attention lets the P position use the S-wave information that follows it, whereas causal attention does not. To test this explanation, we ran a diagnostic on the trained Full-FT models of the full level, reading the origin time at the P arrival only or at the S arrival only. To exclude the effect of picking errors, we count only the validation waveforms on which all models pick both P and S correctly. When read at the P position, the mean error is 0.16--0.17~s for the encoder and 1.1--1.4~s for the two decoder models. When read at the S position, the two become close, at 0.16--0.17~s for the encoder and 0.22--0.24~s for the decoder models. This confirms that the origin-time error of the decoder models arises because the P position cannot see the S wave that follows.

In summary, the macro-architecture of the model has a decisive effect on downstream performance. At the full level, adding a backbone raises the score by about 0.56, and the encoder scores about 0.41 above the decoder, a difference concentrated in origin time estimation, the task that depends on bidirectional attention. These differences are far larger than the pretraining gain under the same setting, which does not exceed 0.021 in absolute value, but this is to be expected: the first two change the structure of the network, whereas pretraining does not change the network itself. The effect of the architecture must therefore be excluded when pretraining is evaluated, and when building a foundation model for seismic monitoring, the first step should be to choose a network architecture that suits the tasks.

\subsection{Effect of the Learning Rate and Training Steps on the Conclusions}
\label{sec:res-protocol}

All comparisons above follow the training protocol described in Section~\ref{sec:method}. For each category of adaptation methods and each initialization, we select a learning rate at which training is stable, and we train every model until its validation score stops improving. The more common practice in related work is to use one learning rate for all models and to train for a fixed number of steps. This section shows that both practices change the measured gain.

\begin{figure*}[t]
  \centering
  \includegraphics[width=0.95\textwidth]{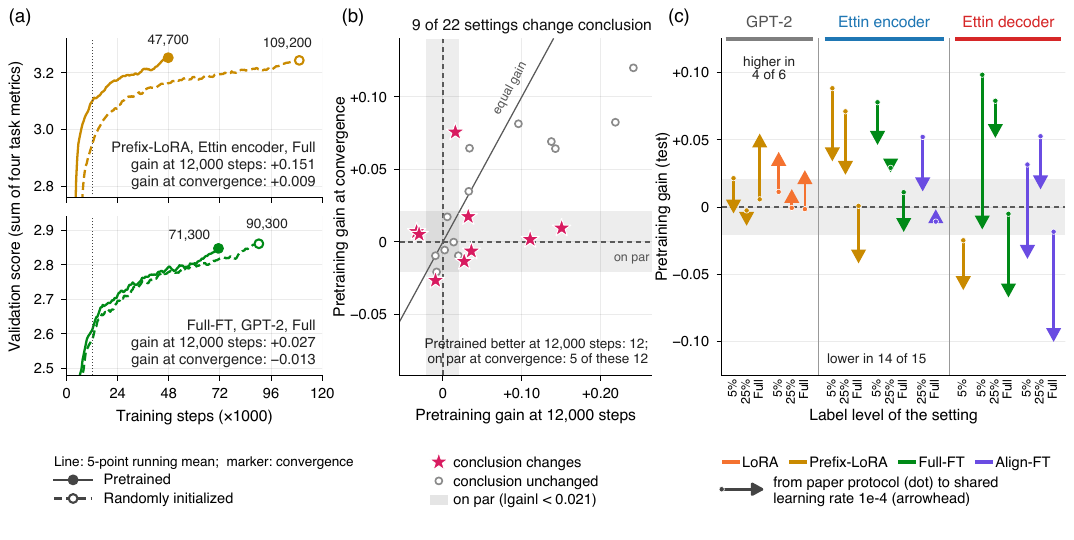}
  \caption{Effect of the number of training steps and of the learning rate on the measured pretraining gain
  (score of the pretrained model minus the score of the randomly initialized model of the same architecture;
  the score is the sum of the four task metrics, maximum 4).
  Panels (a) and (b) use validation scores recorded during training; panel (c) uses test scores.
  (a) Validation score against training step for two settings at the full data level: Prefix-LoRA on the
  Ettin encoder (top) and Full-FT on GPT-2 (bottom). Solid lines are the pretrained model and dashed lines the
  randomly initialized model (5-point running mean); markers give the step at which each model converged, and the
  dotted line marks 12,000 steps. On the Ettin encoder the pretrained model leads by 0.151 at 12,000 steps and
  converges at 47,700 steps, whereas the randomly initialized model trains to 109,200 steps and ends 0.009 behind.
  On GPT-2 a lead of 0.027 at 12,000 steps becomes a gain of $-0.013$ at convergence.
  (b) Pretraining gain read at 12,000 steps against the gain at convergence, one point per setting, for the
  22 settings that can be read at 12,000 steps (Align-FT is still in its alignment stage at that step).
  Grey bands mark $|\mathrm{gain}| < 0.021$, where the two models are on par; the line marks equal gain.
  Stars are the 9 settings whose conclusion (pretrained better, on par, or randomly initialized better)
  differs between the two readings (4 on GPT-2, 2 on the Ettin encoder, 3 on the Ettin decoder); open
  circles are the 13 settings whose conclusion is unchanged. Of the 12 settings in which the pretrained
  model is better at 12,000 steps, 5 are on par at convergence.
  (c) Change of the test gain from the paper protocol (dot) to one learning rate of $10^{-4}$ shared by all
  models (arrowhead), one arrow per setting; colours give the adaptation method. For the GPT-2
  LoRA and Prefix-LoRA settings the protocol trains both models at $3\times10^{-4}$ and the shared setting
  trains both at $10^{-4}$, each to convergence. For the Ettin settings the randomly initialized model is
  trained at $10^{-4}$ in both cases and the pretrained model at $3\times10^{-4}$ (protocol) or $10^{-4}$ (shared).
  With the shared learning rate the gain is higher in 4 of 6 GPT-2 settings and lower in 14 of 15 Ettin
  settings, by up to 0.12.}
  \label{fig:protocol}
\end{figure*}

First, the two kinds of model need different learning rates, and a single learning rate shared by all models distorts the measured gain. If the GPT-2-based models all use $1\times10^{-4}$ and are each trained to convergence, the gain of the LoRA-based methods increases in four of six settings. At the full level, for example, the Prefix-LoRA gain changes from +0.006 to +0.055, which turns an on-par result into a clear advantage of the pretrained model (Fig.~\ref{fig:protocol}c). The reason is that the randomly initialized model is more sensitive to the learning rate. At the full level its score drops by 0.04--0.08, while that of the pretrained model drops by only 0.01--0.03. A considerable part of the gain observed under a shared low learning rate thus reflects an undertrained randomly initialized model, not a real benefit of pretraining. Pretrained models do tolerate a wider range of learning rates. At $3\times10^{-4}$, the pretrained Ettin models train stably, whereas six of the nine completed randomly initialized Ettin models fail to converge. This is an advantage of pretraining in its own right, but restricting both kinds of models to one learning rate wrongly counts it as a difference in downstream performance. For Ettin the bias runs the other way. With $1\times10^{-4}$ for all models, it is the pretrained model that is undertrained, and the gain is underestimated in 14 of 15 settings, by up to 0.12. A shared learning rate therefore distorts the measured gain in a direction that depends on the model, and can seriously mislead the conclusions of an evaluation.

Second, pretrained models usually lead early in training, and randomly initialized models can catch up after longer training, so reading the results at a fixed number of steps changes the conclusions considerably. For each setting, we record whether the pretrained model outperforms the randomly initialized model, is on par with it, or is outperformed by it, using the validation scores recorded during training. At 12,000 steps, the pretrained model outperforms in 12 of 22 settings (Align-FT is excluded because it is still in its alignment stage). After each model is trained to convergence, the advantage disappears in five of them. Compared with the results at convergence, the conclusion changes in nine of the 22 settings, more than one third (Fig.~\ref{fig:protocol}b). The same holds when the mean gain over the first third of training is used: the pretrained model leads in 18 of 30 settings, the advantage disappears in seven of them after convergence, and the conclusion changes in 12 settings in total. A typical example is Prefix-LoRA on the Ettin encoder at the full level (Fig.~\ref{fig:protocol}a). The pretrained model leads by 0.15 at 12,000 steps and converges at about 48,000 steps. The randomly initialized model continues training to about 109,000 steps, and at convergence the two differ by only 0.009. Full-FT on GPT-2 behaves in the same way. At the 25\% and full levels the pretrained model leads at 12,000 steps, and after convergence the randomly initialized model scores slightly higher. At the full level, the randomly initialized model needs about 1.1--1.2 times as many training steps as the pretrained model to reach the same score for GPT-2, and about 1.7 times as many for the Ettin encoder.

The number of training steps, however, does not explain the gain when labels are scarce or when the test data are out of distribution. In eight of the ten settings at the 5\% level, the randomly initialized model never reaches, even at convergence, the score that the pretrained model has at 24,000 steps, and in six of them the shortfall is 0.05--0.11. Across the unseen mixed-level datasets, the pretrained model remains ahead when using the four methods that produce positive gains, at 24,000 and 48,000 steps as well as at the end of training. In these two cases pretraining raises the level that the model finally reaches, not merely the speed of convergence, which is consistent with its conditional effectiveness.

A shared learning rate and a fixed number of training steps both move the measured gain away from its true value. The bias of the former depends on the model, while the latter systematically favors pretrained models. A fair evaluation of pretraining requires selecting the learning rate separately for the two kinds of model and training both to convergence.

\section{Discussion}
\label{sec:discussion}

\subsection{What the Conditional Effectiveness of Pretraining Means}
\label{sec:dis-meaning}

One way to understand the conditional effectiveness of pretraining is that pretraining gives the model a prior. When the downstream data are not enough to determine the model, that is, when labels are scarce, the backbone is frozen, or the test data fall outside the coverage of the training data, this prior decides how the model performs. When the downstream supervision is enough to determine the model, the data take over the role of the prior. This agrees with what is known in other fields. In computer vision, models trained from scratch can reach the same accuracy as pretrained ones when data are abundant and training is long enough~\cite{he2019}. In in-distribution evaluations of time series forecasting, removing or replacing the pretrained language model often does not reduce performance~\cite{tan2024,zheng2025}. Our results show that seismic monitoring is no exception.

This does not mean that pretraining has no value for seismology. The hardest cases in practical monitoring are new networks and new regions with scarce labels, and records that differ strongly from existing data, such as ocean-bottom seismometer records and records at larger epicentral distances. In our experiments, these are precisely the conditions under which pretraining yields a gain. The conditional effectiveness of pretraining is therefore a statement about where pretraining is useful, not about whether it is useful.

\subsection{Implications for Building Foundation Models for Seismic Monitoring}
\label{sec:dis-implications}

First, the benefit of pretraining should be pursued and measured under the conditions where it takes effect. An in-distribution test on a large dataset with abundant labels can hardly show the value of pretraining, because a randomly initialized model reaches the same performance there. Seismic foundation models should aim at transfer with scarce labels and at out-of-distribution generalization, and they should be evaluated mainly in these two cases.

Second, the macro-architecture should be settled before pretraining. In our experiments, the difference between the encoder and the decoder in origin time estimation (mean absolute errors of 0.39~s versus about 2.6~s) is far larger than the pretraining gain under the same setting, and it is equally present in the randomly initialized models. A causal decoder designed for generation tasks does not suit monitoring tasks that need the whole waveform. An unsuitable key design choice in the macro-architecture can limit, before pretraining even begins, the performance that a model can reach.

Third, simply increasing the model size and the amount of pretraining is not enough. Three models whose backbones differ by about 70 times in parameter count, and a model that completed only one quarter of its pretraining, all reach similar downstream scores. This suggests that what currently limits PFMs in seismic monitoring is not the scale of general-purpose pretraining, but more likely how well the pretraining data and objective match the seismic tasks.

Fourth, adaptation methods can bring further improvement and deserve further study. Keeping a pretrained backbone frozen is not worthwhile, and low-rank adaptation does not make full use of the pretrained weights when labels are scarce, whereas adding a distribution-alignment stage before full fine-tuning yields a higher gain at most data levels. How to transfer weights pretrained on other modalities to seismic waveforms more effectively is a direction worth pursuing.

Fifth, broadening the coverage of labeled data may be a second path alongside pretraining. The conditional effectiveness of pretraining implies that, as long as the downstream supervision covers the test target, a randomly initialized model reaches the same performance as a pretrained one. On the pool of five datasets, the pretrained model likewise has no consistent advantage. Self-supervised pretraining on seismic waveforms is still immature. In the meantime, assembling a labeled dataset that covers as many regions, instrument types and event properties as possible and training on it with supervision is a promising alternative route to a seismic foundation model. Such a dataset should be built for coverage of the data distribution, not for size.

\subsection{Recommendations for Evaluation Practice}
\label{sec:dis-eval}

Our results show that conclusions about the effectiveness of pretraining are easily affected by how the evaluation is done. We recommend the following for future evaluations of seismic pretrained models. First, always report the random-init baseline of the same architecture. A comparison with a small task-specific model mixes in the contributions of the architecture and of the model capacity, and cannot show whether pretraining itself is effective. Second, select the learning rate for downstream training separately for the pretrained and the randomly initialized model. Third, train both models to convergence on the downstream task instead of comparing them at a fixed number of steps. Fourth, evaluate in all three cases: with scarce labels, with abundant labels and on unseen datasets. The conclusions change with the conditions, and a conclusion obtained in only one case does not carry over to the others.

\subsection{Limitations and Future Work}
\label{sec:dis-limits}

This study has several limitations. We examine only four single-station monitoring tasks, and whether the conclusions apply to multi-station tasks and to the estimation of other source parameters remains to be tested. Because of the computational cost, most settings were run only once. In addition, although the conditional effectiveness of pretraining holds for all the pretraining modalities that we examined, most of our experiments are carried out on PFMs of other modalities, since very few seismic pretrained models are currently available for comparison. As more and larger foundation models for seismic monitoring appear, the conclusions on pretraining within the same modality should be re-examined, and our evaluation framework can be used directly for this purpose.

\section{Conclusion}
\label{sec:conclusion}

This paper presents a systematic evaluation of pretraining for seismic monitoring. Every pretrained model is evaluated against its random-init baseline and a no-backbone baseline, across five adaptation methods, four data levels and several pretraining modalities. The results show that the value of pretraining is conditional. Pretraining yields a gain when downstream labels are scarce, when the backbone is frozen, or when the test data lie outside the training distribution, whereas in the in-distribution setting with abundant labels and an adequately trained backbone, a randomly initialized model reaches the same performance. This conclusion holds across pretraining modalities, model sizes and amounts of pretraining. An unsuitable macro-architecture can affect downstream performance far more than pretraining does; bidirectional attention, for example, is critical for origin time estimation. We also find that a shared learning rate and a fixed number of training steps distort the measured pretraining gain. For a fair evaluation, the learning rate must be selected separately for the pretrained and the randomly initialized model, and both must be trained to convergence. These results indicate that work on seismic foundation models should shift its focus to transfer with scarce labels and to out-of-distribution generalization, first settle on a macro-architecture that suits the monitoring tasks, and verify the benefit of pretraining in strictly controlled comparisons.

\ifCLASSOPTIONcaptionsoff
  \newpage
\fi

\bibliographystyle{IEEEtran}
\bibliography{refs}

\makeatletter
\renewenvironment{table}[1][]{\par\addvspace{14pt}\noindent\begin{minipage}{\linewidth}\def\@captype{table}\centering}{\end{minipage}\par\addvspace{14pt}}
\renewenvironment{table*}[1][]{\par\addvspace{14pt}\noindent\begin{minipage}{\linewidth}\def\@captype{table}\centering}{\end{minipage}\par\addvspace{14pt}}
\makeatother
\newcommand{\appendixsplit}{\end{strip}\clearpage\onecolumn}
\begin{strip}
\appendices
\section{Additional Results}

\begin{table*}[!htbp]
\caption{Scores (pretrained / randomly initialized) and gains of GPT-2 for each adaptation method and data level. The scores of the mixed level are means over the five unseen datasets.}
\label{tab:gpt2_all}
\centering
\footnotesize
\setlength{\tabcolsep}{6pt}
\begin{tabular}{lcccc}
\hline
Method & 5\% & 25\% & Full & Mixed \\
\hline
Frozen & 2.449 / 2.291 (+0.158) & 2.565 / 2.497 (+0.068) & 2.630 / 2.566 (+0.064) & 1.356 / 1.251 (+0.105) \\
LoRA & 2.506 / 2.495 (+0.011) & 2.687 / 2.688 ($-$0.001) & 2.704 / 2.706 ($-$0.002) & 1.850 / 1.754 (+0.097) \\
Prefix-LoRA & 2.638 / 2.617 (+0.021) & 2.824 / 2.827 ($-$0.003) & 2.862 / 2.856 (+0.006) & 1.807 / 1.460 (+0.348) \\
Full-FT & 2.514 / 2.442 (+0.073) & 2.739 / 2.751 ($-$0.012) & 2.828 / 2.849 ($-$0.021) & 1.801 / 1.829 ($-$0.028) \\
Align-FT & 2.482 / 2.449 (+0.033) & 2.748 / 2.741 (+0.007) & 2.856 / 2.827 (+0.028) & 1.827 / 1.780 (+0.047) \\
No backbone & 1.718 & 2.183 & 2.289 & 0.493 \\
\hline
\end{tabular}
\end{table*}
\appendixsplit %

\begin{table}[!htbp]
\caption{Gains of GPT-2 on each unseen dataset at the mixed level.}
\label{tab:gpt2_unseen}
\centering
\footnotesize
\setlength{\tabcolsep}{3.5pt}
\begin{tabular}{lcccccc}
\hline
Method & CWA & PiSDL & Iquique & OBS & CREW & Mean \\
\hline
Frozen & +0.139 & +0.169 & $-$0.024 & +0.152 & +0.090 & +0.105 \\
LoRA & +0.007 & +0.031 & $-$0.035 & +0.371 & +0.109 & +0.097 \\
Prefix-LoRA & +0.020 & +0.249 & +0.032 & +1.129 & +0.309 & +0.348 \\
Full-FT & $-$0.020 & $-$0.029 & $-$0.017 & $-$0.082 & +0.006 & $-$0.028 \\
Align-FT & +0.011 & +0.011 & $-$0.036 & +0.167 & +0.082 & +0.047 \\
\hline
\end{tabular}
\end{table}

\begin{table*}[!htbp]
\caption{Mean epicentral-distance error (km, pretrained / randomly initialized) of GPT-2 on waveforms outside the training range (distance $>$134~km) at the mixed level. The share of out-of-range waveforms in each dataset is given in parentheses.}
\label{tab:dist_err}
\centering
\footnotesize
\setlength{\tabcolsep}{6pt}
\begin{tabular}{lccccc}
\hline
Method & CWA (20\%) & PiSDL (1\%) & Iquique (41\%) & OBS (51\%) & CREW (82\%) \\
\hline
Frozen & 23.3 / 30.3 & 75.9 / 92.1 & 20.5 / 27.0 & 134.1 / 140.3 & 53.9 / 59.4 \\
LoRA & 12.3 / 13.0 & 39.7 / 52.3 & 10.4 / 10.9 & 56.9 / 79.0 & 22.3 / 25.6 \\
Prefix-LoRA & 11.6 / 16.0 & 61.3 / 60.8 & 12.2 / 16.5 & 74.4 / 134.2 & 23.2 / 31.7 \\
Align-FT & 11.9 / 11.9 & 35.4 / 42.8 & 9.1 / 9.4 & 69.3 / 78.7 & 22.1 / 24.3 \\
\hline
\end{tabular}
\end{table*}

\begin{table*}[!htbp]
\caption{Scores (pretrained / randomly initialized) and gains of PFMs with different pretraining modalities, sizes and amounts of pretraining at the 5\% level. Params: parameters of the backbone in millions. For the checkpoint at one quarter of pretraining, only the score of the pretrained model is listed.}
\label{tab:pfms}
\centering
\footnotesize
\setlength{\tabcolsep}{6pt}
\begin{tabular}{llccc}
\hline
Model & Pretraining data & Params & Frozen & LoRA \\
\hline
GPT-2 & Text & 86 & 2.449 / 2.291 (+0.158) & 2.506 / 2.495 (+0.011) \\
Ettin encoder 32M & Text & 13 & 2.805 / 1.985 (+0.820) & 2.972 / 2.845 (+0.127) \\
Ettin encoder 150M & Text & 110 & 2.849 / 2.056 (+0.793) & 2.970 / 2.888 (+0.082) \\
Ettin encoder 1B & Text & 938 & 2.816 / 2.441 (+0.375) & 2.963 / 2.879 (+0.085) \\
\makecell[l]{Ettin encoder 150M\\(one quarter of pretraining)} & Text & 110 & 2.874 & 2.968 \\
wav2vec 2.0 & Speech & 90 & 2.692 / 2.679 (+0.013) & 2.960 / 2.863 (+0.097) \\
MOMENT & Time series & 85 & 2.249 / 2.182 (+0.067) & 2.947 / 2.910 (+0.037) \\
\hline
\end{tabular}
\end{table*}

\begin{table}[!htbp]
\caption{Scores (pretrained / randomly initialized) and gains of SeisLM at the full level, evaluated on the 6,422 test waveforms not seen in its pretraining.}
\label{tab:seislm}
\centering
\footnotesize
\setlength{\tabcolsep}{6pt}
\begin{tabular}{lcc}
\hline
Method & Score & Gain \\
\hline
Frozen & 1.852 / 1.668 & +0.184 \\
LoRA & 3.158 / 3.115 & +0.043 \\
Full-FT & 3.247 / 3.244 & +0.004 \\
\hline
\end{tabular}
\end{table}

\begin{table*}[!htbp]
\caption{Scores (pretrained / randomly initialized) and gains of the Ettin encoder and decoder (150M) for all available adaptation methods and data levels. Pretrained models are trained at a learning rate of $3\times10^{-4}$ and randomly initialized models at $1\times10^{-4}$. $^{\dagger}$: the pretrained model is only available at $1\times10^{-4}$. ---: not run.}
\label{tab:ettin_all}
\centering
\footnotesize
\setlength{\tabcolsep}{6pt}
\begin{tabular}{llccc}
\hline
Model & Method & 5\% & 25\% & Full \\
\hline
Encoder & Frozen & 2.849 / 2.056 (+0.793) & 3.025 / 2.756 (+0.270)$^{\dagger}$ & 3.118 / 2.840 (+0.277) \\
Encoder & LoRA & 2.970 / 2.888 (+0.082) & --- & --- \\
Encoder & Prefix-LoRA & 3.044 / 2.956 (+0.088) & 3.209 / 3.138 (+0.071) & 3.228 / 3.227 (+0.001) \\
Encoder & Full-FT & 2.903 / 2.825 (+0.078) & 3.125 / 3.096 (+0.029) & 3.257 / 3.246 (+0.011) \\
Encoder & Align-FT & 2.908 / 2.875 (+0.033) & 3.139 / 3.086 (+0.052) & 3.232 / 3.242 ($-$0.011) \\
\hline
Decoder & Frozen & 2.423 / 2.078 (+0.345) & 2.599 / 2.439 (+0.160)$^{\dagger}$ & 2.676 / 2.483 (+0.193)$^{\dagger}$ \\
Decoder & Prefix-LoRA & 2.497 / 2.522 ($-$0.025) & 2.781 / 2.801 ($-$0.020)$^{\dagger}$ & 2.869 / 2.891 ($-$0.022)$^{\dagger}$ \\
Decoder & Full-FT & 2.457 / 2.358 (+0.098) & 2.662 / 2.583 (+0.079) & 2.843 / 2.848 ($-$0.005) \\
Decoder & Align-FT & 2.473 / 2.441 (+0.032) & 2.682 / 2.629 (+0.053) & 2.828 / 2.847 ($-$0.018) \\
\hline
\end{tabular}
\end{table*}

\end{document}